\documentclass[10pt,twocolumn,letterpaper]{article}

\usepackage[pagenumbers]{cvpr} 

\usepackage{xspace}
\newcommand{\methodname}{\textit{SMORE}\xspace}
\newcommand{\modelname}{\textit{GPI-Net}\xspace}

\newcommand\blfootnote[1]{%
  \begingroup
  \renewcommand\thefootnote{}\footnote{#1}%
  \addtocounter{footnote}{-1}%
  \endgroup
}

\usepackage{algorithm}
\usepackage{algpseudocode}
\usepackage{amsmath}
\usepackage{multirow}
\usepackage{graphicx}
\usepackage{booktabs}
\usepackage{pifont}
\usepackage{subcaption}
\usepackage{bm}
\usepackage{stfloats}
\usepackage[table]{xcolor}

\DeclareRobustCommand{\capbox}[2]{{\setlength{\fboxsep}{1pt}\smash{\colorbox{#1}{\strut #2}}}}
\algdef{SE}[SUBALG]{Indent}{EndIndent}{}{\algorithmicend\ }%
\algtext*{Indent}
\algtext*{EndIndent}

\newcommand{\xmark}{\ding{55}}

\definecolor{cvprblue}{rgb}{0.21,0.49,0.74}
\usepackage[pagebackref,breaklinks,colorlinks,allcolors=cvprblue]{hyperref}

\def\confName{CVPR}
\def\confYear{2027}

\title{SMORE: Scene Modeling Regularization for Zero-Shot Video Restoration}

\author{Yujin Ham\textsuperscript{*}\textsuperscript{$\dagger$} \\
Rice University \\
Houston, TX, USA \\
{\tt\small yh106@rice.edu}
\and
{Abhinau K. Venkataramanan\textsuperscript{$\dagger$} \quad Hamid R. Sheikh \quad Seok-Jun Lee} \\
Samsung Research America \\
Plano, TX, USA \\
{\tt\small \{abhinau.v, hr.sheikh, seokjun1.lee\}@samsung.com}
}

\begin{document}

\twocolumn[{%
    \renewcommand\twocolumn[1][]{#1}%
    \maketitle
    \begin{center}
    \captionsetup{type=figure}
   \includegraphics[width=\linewidth]{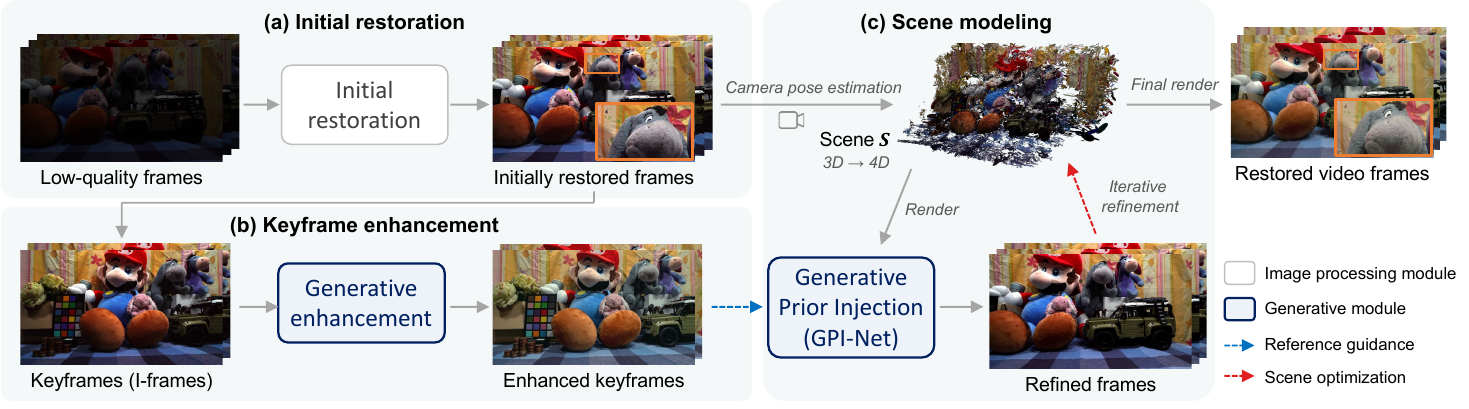}
    \caption{\textbf{Consistent generative video restoration via scene modeling.} Our method \methodname takes a low-quality (here, low-light) video as input and restores it as a scene. After an initial restoration (a), an image generative model then enhances a small set of keyframes with high-quality details (b). The scene is then optimized from the restored frames, while \modelname refines its renderings using the nearest enhanced keyframe as reference (c). A spatio-temporally consistent restored video is rendered from the final scene.}
    \label{fig:overview}
\end{center}

}]

\maketitle
\blfootnote{\textsuperscript{*}Work completed during internship at Samsung Research America}
\blfootnote{\textsuperscript{$\dagger$}Equal contribution}

\begin{abstract}
The success of image generative models in restoring degraded images has led to heightened interest in the use of generative priors for video restoration. However, video generative models demand a significantly larger scale of data and compute than image models, and applying an image model to each frame independently causes temporal inconsistency in restored videos. 
We propose \methodname, a zero-shot image-to-video restoration framework, requiring no training on paired videos or target datasets, that restores the scene rather than the frames. We reconstruct the captured scene using a novel view synthesis model and restore a sparse set of keyframes with a pretrained image generative model. A one-step reference-guided network then propagates their appearance into the scene. Finally, we render the restored video from the optimized scene.
Hence, temporal consistency is implicitly enforced by shared scene geometry, enabling the use of strong image models without expensive per-frame generation.
\methodname offers a modular framework that generalizes across degradation classes, which we demonstrate by performing both low-light video enhancement and video super-resolution. \methodname achieves the best perceptual video quality among zero-shot methods across all benchmarks, and even outperforms supervised methods in low-light enhancement.
\end{abstract}    
\section{Introduction}
\label{sec:intro}

Video restoration aims to recover clean videos from degraded captures affected by low light, low resolution, blur, haze, and other degradations. Low-light captures have few photons and a poor signal-to-noise ratio, burying under-exposed regions in noise, while low-resolution or blurry footage lacks fine details. Due to the inherent information loss, generative restoration aims to supply missing information using strong generative priors. Image generative models have achieved remarkable success for super-resolution~\cite{saharia2022image,wang2024exploiting}, low-light enhancement~\cite{yi2023diffretinex,hou2023global}, and blind restoration~\cite{lin2024diffbir}.

However, extending generative priors to video is non-trivial. Video generative models natively learn temporal consistency but require large volumes of training videos and compute, in some cases millions of training pairs~\cite{wang2026seedvr2}. Applying an image model to each frame independently is far cheaper, but stochastic sampling produces different details in every frame, causing flicker. This has sparked an interest in zero-shot image-to-video methods that adapt image generative models for video restoration and reduce flicker by coordinating multi-step sampling across frames~\cite{kwon2025solving,kwon2025vision,yeh2024diffir2vr}. However, these methods couple only neighboring frames, so details generated for the same scene content can still drift across the video.

In this work, we address this limitation by adopting a scene-level perspective through \methodname: \textbf{S}cene \textbf{MO}deling regularization for video \textbf{RE}storation. In short, \methodname achieves temporally-consistent image-to-video restoration by restoring the \textit{scene}, rather than the frames. We leverage the fact that real-world videos often capture the same scene from multiple camera viewpoints, with its content potentially evolving over time. Novel view synthesis (NVS)~\cite{mildenhall2020nerf,kerbl20233d,wu20244d} provides a natural mechanism to leverage this information by associating observations from different viewpoints through common scene geometry. This allows appearance information to propagate across viewpoints while preserving geometric consistency.

We further use this formulation to incorporate image-based generative priors into the scene for video restoration. Specifically, we generatively restore a sparse set of keyframes and propagate their enhanced details to other views during scene optimization, iteratively refining the scene representation to improve its visual quality.
Although the restored keyframes may not be perfectly consistent with one another, details that disagree across views cannot all be jointly explained by one scene. Thus, NVS-based scene modeling implicitly regularizes generative restoration by enforcing cross-view consistency while propagating generative information throughout the sequence, without requiring video-specific training. Finally, we render the restored video from the optimized scene.

In summary, we make the following contributions.
\begin{enumerate}
    \item We propose \textbf{\methodname}, a zero-shot video restoration framework leveraging image generative priors through scene modeling. To our knowledge, this is the first use of NVS to regularize image-to-video restoration.
    \item We introduce \textbf{Generative Prior Injection}, which propagates generative details from sparse keyframes into the scene using a one-step reference-guided network.
    \item We demonstrate \methodname on low-light video enhancement and video super-resolution, achieving the best video quality across all zero-shot benchmarks.
\end{enumerate}

\section{Related Work}
\label{sec:related}

\subsection{Supervised Video Restoration}
\label{sec:related_supervised}

Supervised restoration methods learn a mapping from degraded to clean inputs using paired training data. For low-light enhancement, image methods either map dark inputs directly to normal-light outputs~\cite{lore2017llnet,chen2018learning,guo2020zero,xu2022snr} or estimate illumination under the Retinex model~\cite{land1971retinex,wei2018deep,zhang2019kindling,wang2019underexposed,wu2022uretinex,cai2023retinexformer}. Video methods add temporal modeling through frame alignment~\cite{wang2021seeing,lin2024stasunet}, recurrent or state-space aggregation~\cite{wu2025starnet,huang2025bvimamba,liang2026anymod}, cross-frame Retinex constraints~\cite{xu2025low,wang2025retinexmcnet}, iterative illumination adjustment~\cite{fu2023dancing,wang2025rethinking}, or synthetic motion~\cite{zhang2021stablellve}. Video super-resolution (VSR) has developed along similar lines, from alignment-based networks~\cite{wang2019edvr} to models trained on synthetic real-world degradations~\cite{wang2021real,chan2022investigating}.

More recent methods train generative video models, using conditional diffusion for low-light video~\cite{lin2024low,wang2026dl} and pretrained image or video diffusion backbones for VSR~\cite{zhou2024upscale,li2025diffvsr,xie2025star}, with DOVE~\cite{zheng2025dove}, SeedVR2~\cite{wang2026seedvr2}, and FlashVSR~\cite{zhuang2026flashvsr} reducing sampling to a single step. Closest to our work, SparkVSR~\cite{yu2026sparkvsr} also propagates restoration from sparse enhanced keyframes, but by training a video diffusion model, whereas we propagate through scene geometry. All of these methods require task-specific training on paired videos.

\subsection{Zero-Shot Image-To-Video Restoration}

Diffusion models are widely used for image restoration. Some are trained for a specific task, such as super-resolution~\cite{saharia2022image,yue2023resshift}, deblurring~\cite{whang2022deblurring,chen2023hierarchical}, inpainting~\cite{saharia2022palette}, and low-light enhancement~\cite{zhou2023pyramid,hou2023global,yi2023diffretinex,li2024lightdiff}. Others reuse a pretrained generative model as a prior, for super-resolution~\cite{wang2024exploiting,wu2024seesr}, inpainting~\cite{lugmayr2022repaint}, low-light enhancement~\cite{lv2024fourierdiff}, and blind restoration~\cite{fei2023gdp,lin2024diffbir}.
However, since sampling is stochastic, applying such a model to each video frame independently produces different details in each frame, leading to the appearance of flicker. We refer to the task of using image priors to restore videos as ``image-to-video restoration''. Adding temporal layers to these image models requires paired video training (Sec.~\ref{sec:related_supervised}), while blind video temporal consistency methods~\cite{bonneel2015blind,lai2018learning,lei2020blind} post-process per-frame results, tending to smooth over inconsistent details rather than reconcile them.

Zero-shot methods instead enforce consistency during sampling, coupling the image model across frames without any training. SVI~\cite{kwon2025solving} and VISION-XL~\cite{kwon2025vision} synchronize sampling within a batch of frames. DiffIR2VR-Zero~\cite{yeh2024diffir2vr} warps latents and merges tokens along optical flow, ZVRD~\cite{cao2025zero} replaces spatial self-attention with temporal attention, and Warped Diffusion~\cite{daras2024warped} guides sampling toward solutions that are equivariant to the warps between frames. However, these methods constrain only neighboring frames, not distant ones.

\subsection{Shared Scene Representations}

Another way to make video processing consistent is to tie all frames to a single shared representation. This idea has been developed mainly for video editing, where a clean video is fitted with layered 2D atlases~\cite{kasten2021layered}, a canonical image with a deformation field~\cite{ouyang2024codef}, or 3D Gaussians~\cite{shin2025enhancing}, so that an edit stays consistent across frames. Layered neural atlases~\cite{kasten2021layered} and CoDeF~\cite{ouyang2024codef} require custom representations, while Video-3DGS \cite{shin2025enhancing} uses a video editing model. In contrast, \methodname restores videos using only image generative priors and is agnostic to the choice of scene representation.

NeRF~\cite{mildenhall2020nerf} and 3D Gaussian Splatting (3DGS)~\cite{kerbl20233d} optimize a 3D representation from posed images, and dynamic variants extend it over time~\cite{pumarola2021d,yang2024deformable,wu20244d,luo2026instant4d}. Several works reconstruct clean scenes from degraded captures, including noisy or low-light images~\cite{mildenhall2022nerf,wang2023lighting,cui2024aleth}, motion blur~\cite{lee2025dietgs}, and low-resolution 3D inputs~\cite{shen2024supergaussian}. These methods aim at novel view synthesis, and most build a model of the degradation into the scene representation, so supporting another degradation typically requires changing the representation. \methodname instead keeps the scene model fixed and adapts to new degradations through its initial restoration and generative prior injection.

While \methodname uses 3D reconstruction to improve generative restoration, generative models have also been used to improve 3D reconstructions. Instruct-NeRF2NeRF~\cite{haque2023instruct} edits a scene by repeatedly rendering the training views, editing them using an image diffusion model, and retraining on the edited views. For sparse-view reconstruction, GS-GS~\cite{kong2025gsgs} synthesizes pseudo-views with image diffusion, while 3DGS-Enhancer~\cite{liu20243dgs}, Zhong~\etal~\cite{zhong2025taming}, and GSFixer~\cite{yin2026gsfixer} repair rendered views with video diffusion. Difix3D+~\cite{wu2025difix3d} does so using a single-step image model conditioned on a reference view, which makes refinement cheap enough to run inside the optimization loop. GPI follows a similar strategy, but is fine-tuned to remove task-specific degradations while propagating generative detail from restored keyframes.

\section{Methods}
\label{sec:methods}

\begin{figure*}[t!]
  \centering
   \includegraphics[width=\linewidth]{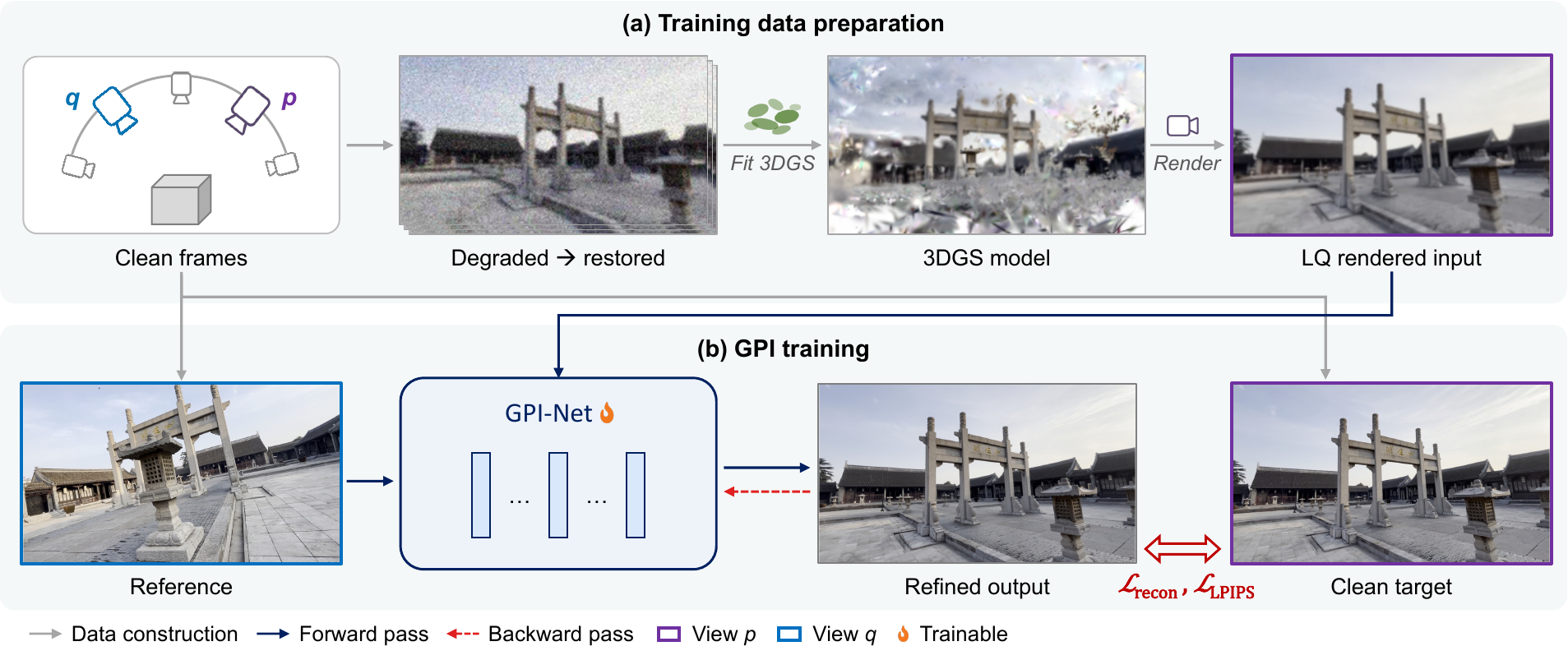}

   \caption{\textbf{Generative Prior Injection (GPI) Training Overview.} (a) \emph{Training data preparation:} We degrade clean DL3DV frames, apply initial restoration, and train 3DGS with early stopping. (b) \emph{GPI training:} We train $\modelname$ using triplets of a low-quality rendering, a clean reference, and the corresponding clean target, with reconstruction and perceptual losses. The viewpoint difference between input and reference simulates that between training views and enhanced keyframes at inference. Each input-reference pair is processed independently, without temporal context.}
   \label{fig:gpi_training}
\end{figure*}

\subsection{Overview}
\label{sec:overview}

Given a degraded input video $\mathcal{X}=\{X_t\}_{t=1}^{T}$, our goal is to restore it while maintaining temporal consistency across frames. We view a video as temporally consistent when its frames $F_t$ can be explained as different views of an underlying (possibly time-varying) scene $\mathcal{S}$, i.e., \(F_t = \mathcal{R}\left(\mathcal{S}, c(t), t\right)\), where $c(t)$ denotes the camera pose at time $t$ and $\mathcal{R}$ renders the scene from that viewpoint. This formulation suggests that temporal consistency can be encouraged through scene regularization, where a shared scene representation provides a structural constraint on frame restoration and promotes consistency across different viewpoints.

\methodname is a modular framework for general video restoration tasks, which we demonstrate through low-light video enhancement (LLVE) and video super-resolution (VSR). As shown in Fig.~\ref{fig:overview}, we first perform task-specific initial restoration (Sec.~\ref{sec:initial_enhancement}) to prepare the frames for subsequent processing. We then extract a sparse set of keyframes to summarize the video and enhance them using an image generative model (Sec.~\ref{sec:keyframes}). The enhanced keyframes serve as appearance references during scene modeling, where Generative Prior Injection (GPI) uses a one-step network, \modelname, to transfer their details and textures to the views that supervise $\mathcal{S}$ (Sec.~\ref{sec:scene_modeling}). Although keyframe enhancement and prior injection operate on individual frames, their outputs are fused into a shared scene representation, from which the final video is rendered, promoting multi-view consistency across frames.

\subsection{Task-Specific Initial Restoration}
\label{sec:initial_enhancement}

The initial restoration stage aligns low-quality inputs with the output domain using only lightweight image processing, which improves camera pose estimation, generative keyframe enhancement, and scene modeling.

For LLVE, we compute a robust brightness scale for each frame from its 99th-percentile intensity $p_{99}(X_t)$, rather than the maximum intensity, to reduce sensitivity to outliers. We set $\alpha_t = 245 / p_{99}(X_t)$ and obtain the brightened frame as $\mathrm{clip}(\alpha_t X_t,0,255)$, where the target value 245 leaves headroom before saturation. We then denoise the brightened frame with BM3D~\cite{dabov2007image}, using a noise level estimated automatically from the frame~\cite{donoho1994ideal}, to obtain the initially restored frame $\tilde{X}_t$. For VSR, we upsample low-resolution frames to the target resolution with bicubic interpolation to obtain $\tilde{X}_t$.

\subsection{Keyframe-Based Scene Summarization}
\label{sec:keyframes}

As in prior work~\cite{yu2026sparkvsr}, we summarize the video using a sparse set of keyframe indices $\mathcal{K}\subset\{1,\dots,T\}$, which serve as references for generative enhancement. When the input is a compressed video, we use its intra-coded frames (I-frames) as keyframes. Encoders typically insert I-frames at regular intervals and at scene changes, using them to predict subsequent frames. Each I-frame therefore begins a segment of frames with closely related content and serves as a summary of that segment. When I-frame information is unavailable, such as when the input is given as an image sequence, we instead sample every $s$-th frame. We assume each video depicts a single scene without cuts, which holds for all evaluated benchmarks.

We then enhance each initially restored keyframe $\tilde{X}_{k \in \mathcal{K}}$ independently, using off-the-shelf FLUX.2-dev~\cite{flux-2-2025} in a zero-shot manner to obtain the enhanced keyframes $\hat{X}_{k \in \mathcal{K}}$. The task-specific text prompts are provided in Supplementary. The expensive generative model is therefore applied only to a small fraction of the frames. The enhanced keyframes then serve as appearance references during generative prior injection (Sec.~\ref{sec:scene_modeling}), integrating generative priors into $\mathcal{S}$. 

\subsection{Reference-Guided Scene Modeling}
\label{sec:scene_modeling}

To perform scene modeling, we first estimate camera poses and an initial point cloud from $\tilde{X}_t$ using VGGT~\cite{wang2025vggt}, followed by bundle adjustment~\cite{triggs1999bundle, agarwal2010bundle}. The poses and point cloud are then used to reconstruct the scene, as outlined in Algorithm~\ref{alg:reference_guided_nvs}.

\noindent\textbf{Scene Reconstruction.} 
Although \methodname is agnostic to the choice of scene representation, we use Gaussian Splatting \cite{kerbl20233d} in our implementation.  We first optimize a static 3D Gaussian Splatting (3DGS) representation with Splatfacto~\cite{xu2024splatfacto,kerbl20233d,tancik2023nerfstudio} for $N_{static}$ iterations, using only the initially restored frames. We then ``lift'' the optimized static 3D Gaussians to 4D to initialize a 4D Gaussian Splatting (4DGS) representation~\cite{yang2024real}, enabling the scene model to accommodate dynamic content. During this initialization, we set the temporal center of each Gaussian to $T/2$ and initialize its temporal spherical harmonic coefficients to zero. The 4D representation is then optimized until $N_{recon}$ total iterations.

\noindent\textbf{Scene Refinement using Generative Prior Injection.} 
Since generative restoration is applied directly only to the selected keyframes $\hat{X}_{k \in\mathcal{K}}$, Generative Prior Injection (GPI) is responsible for propagating the restored appearance into the scene representation $\mathcal{S}$. After $N_{recon}$ iterations, we refine the training views every $P$ iterations until $M$ total iterations are reached. At each cycle, \modelname takes the current rendering at each training view as input and uses the temporally nearest enhanced keyframe as an appearance reference. It transfers the restored textures and details from the reference while preserving the input viewpoint (Sec.~\ref{sec:gpi_training}). The refined views replace their corresponding training targets, and scene optimization continues on the updated targets, progressively incorporating the restored appearance into $\mathcal{S}$. Finally, we render the restored video as $\hat{Y}_t = \mathcal{R}(\mathcal{S}, c(t), t)$ at the input camera poses.

\begin{figure*}[t!]
  \centering
  \begin{subfigure}[t]{0.47\linewidth}
    \centering
    \includegraphics[width=\linewidth]{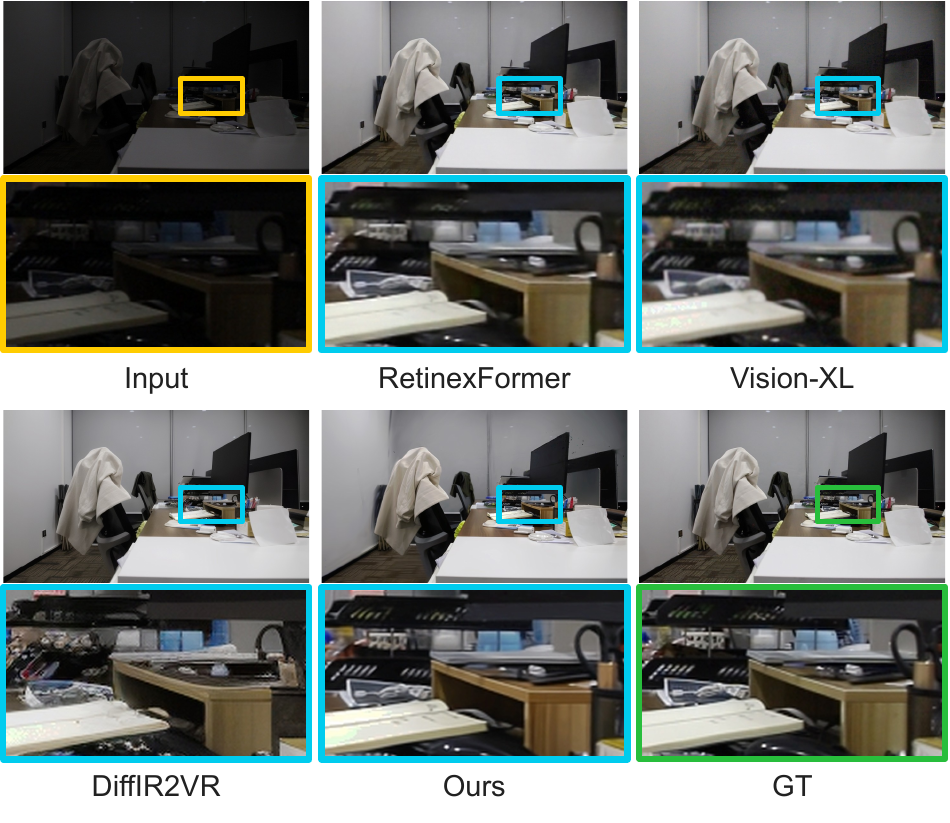}
    \caption{LLVE on SDSD-Indoor pair 70, frame 11}
    \label{fig:llve_single}
  \end{subfigure}
  \hfill
  \begin{subfigure}[t]{0.47\linewidth}
    \centering
    \includegraphics[width=\linewidth]{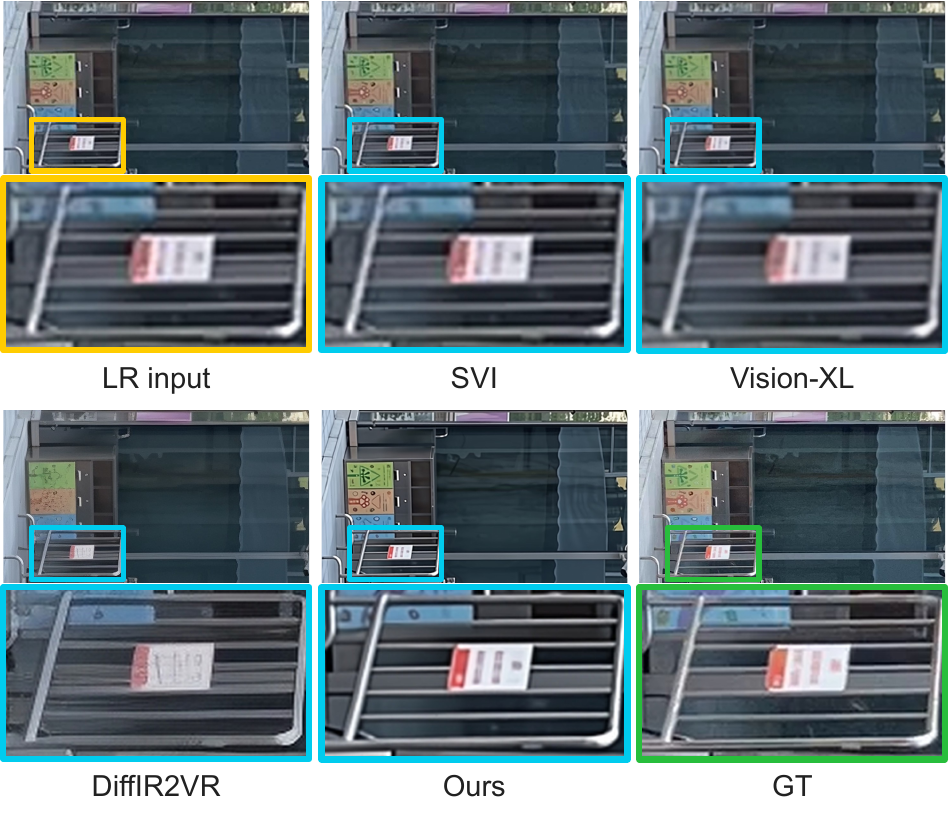}
    \caption{VSR on RealVSR scene 088, frame 1}
    \label{fig:vsr_single}
  \end{subfigure}
  \caption{
    \textbf{Qualitative comparison.} Each cell shows the full frame (top) and the boxed region magnified (bottom).
  }
  \label{fig:qualitative_single}
\end{figure*}

\subsection{Generative Prior Injection Training}
\label{sec:gpi_training}
\begin{algorithm}[t!]
\caption{Reference-Guided Scene Optimization}
\label{alg:reference_guided_nvs}
\begin{algorithmic}
\Require Initially restored frames $\tilde{\mathcal{X}}$, camera views $\mathcal{C}$, enhanced keyframes $\{\hat{X}_k\}_{k\in\mathcal{K}}$, trained \modelname $\mathcal{G}$
\Ensure Optimized 4D model $\mathcal{S}$
\State $\mathcal{Y} \gets \tilde{\mathcal{X}}$ \Comment{Initial training targets}
\Statex \textbf{Stage 1: Scene Reconstruction}
\Indent
    \Statex \hspace{\algorithmicindent}\textbf{Stage 1.1: Static Reconstruction}
    \For{step $= 1$ \textbf{to} $N_{static}$}
        \State Train 3D model $\mathcal{S}_{static}$ on $(\mathcal{Y},\mathcal{C})$
    \EndFor
    \Statex \hspace{\algorithmicindent}\textbf{Stage 1.2: Dynamic Reconstruction}
    \State Initialize $\mathcal{S}$ from $\mathcal{S}_{static}$
    \For{step $= N_{static}+1$ \textbf{to} $N_{recon}$}
        \State Train 4D model $\mathcal{S}$ on $(\mathcal{Y},\mathcal{C})$
    \EndFor
\EndIndent
\Statex \textbf{Stage 2: Iterative GPI Refinement}
\For{step $= N_{recon}+1$ \textbf{to} $M$}
    \If{step $\bmod P = 0$} \Comment{Refresh targets}
        \For{$t = 1$ \textbf{to} $T$}
            \State $r \gets \arg\min_{k\in\mathcal{K}} |t-k|$
            \State $Y_t \gets \mathcal{G}\big(\mathcal{R}(\mathcal{S}, c(t), t),\, \hat{X}_r\big)$
        \EndFor
        \State $\mathcal{Y} \gets \{Y_t\}_{t=1}^{T}$
    \EndIf
    \State Train $\mathcal{S}$ on $(\mathcal{Y},\mathcal{C})$
\EndFor
\end{algorithmic}
\end{algorithm}

The training methodology for \modelname is illustrated in Fig.~\ref{fig:gpi_training}. We construct a separate training dataset for each restoration task using 1,000 scenes from DL3DV-10K~\cite{ling2024dl3dv}, which provides multi-view video frames with camera poses. For LLVE, we darken each frame by a factor randomly sampled from $[0.01, 0.3]$ and add Gaussian noise with a randomly sampled noise level. For VSR, we adopt the degradation process of RealBasicVSR~\cite{chan2022investigating}. The degraded frames are then processed with the initial restoration described in Sec.~\ref{sec:initial_enhancement}. We subsequently train 3DGS on these initially restored frames and save renderings from partially optimized models. These renderings contain both residual degradation and novel-view synthesis artifacts, resembling the renderings that \modelname refines during scene optimization. We emphasize that we use videos only to generate scene representations, and all subsequent training is carried out on individual images.

Each training sample is a triplet consisting of a degraded rendering, a reference frame, and a clean target. The clean target is the original frame at the camera pose of the rendering. The reference is a clean frame randomly sampled from the same scene, introducing viewpoint differences between the input and reference to simulate the relationship between training views and enhanced keyframes. This formulation encourages \modelname to transfer high-quality appearance from the reference while retaining the scene content and viewpoint of the input. We train \modelname with a reconstruction loss $\mathcal{L}_{recon}$ and a perceptual loss $\mathcal{L}_{LPIPS}$ between its output and the clean target. At inference time, the enhanced keyframes serve as references. Although these may contain generated details that are not fully consistent with the scene, details that disagree across views are reconciled during scene optimization. In both training and inference, \modelname operates on individual input-reference image pairs and receives no temporal context.

\section{Experiments}
\label{sec:experiments}

\begin{table*}[t]
\centering
\caption{\textbf{Quantitative comparison on (a) low-light video enhancement and (b) video super-resolution.} Zero-shot methods are marked with $^\ast$; the others are supervised. FR and NR denote full-reference and no-reference metrics, respectively. Best and second-best results are shown in \textbf{bold} and \underline{underlined}, respectively. The best result among zero-shot methods is highlighted in \capbox{yellow!40}{yellow}, or in \capbox{red!25}{red} for the video quality metrics. $^\dagger$On BVI, supervised methods are evaluated out-of-domain, as no checkpoints trained on this dataset are available.}
\label{tab:quantitative}
\begin{subtable}[t]{0.497\textwidth}
\centering
\caption{Low-light video enhancement}
\label{tab:quant_llve}
\resizebox{\linewidth}{!}{%
\begin{tabular}{l ccc cc cc}
\toprule
\multicolumn{1}{c}{\multirow{2}{*}{Method}} & \multicolumn{3}{c}{Fidelity (FR)} & \multicolumn{2}{c}{Frame Quality (NR)} & \multicolumn{2}{c}{\textbf{Video Quality (NR)}} \\
\cmidrule(lr){2-4} \cmidrule(lr){5-6} \cmidrule(lr){7-8}
& PSNR$\uparrow$ & SSIM$\uparrow$ & LPIPS$\downarrow$ & MUSIQ$\uparrow$ & CLIP-IQA$\uparrow$ & \textbf{FasterVQA}$\uparrow$ & \textbf{DOVER}$\uparrow$ \\
\midrule
\rowcolor[gray]{0.96}
\multicolumn{8}{c}{SDSD-Indoor~\cite{wang2021seeing}} \\
StableLLVE~\cite{zhang2021stablellve}     & 29.21 & 0.8476 & 0.1948 & 39.86 & 0.1743 & 0.4533 & 0.1300 \\
SDSDNet~\cite{wang2021seeing}             & 27.86 & 0.7793 & 0.1378 & 44.26 & 0.2052 & 0.5128 & 0.2149 \\
Retinexformer~\cite{cai2023retinexformer} & \textbf{29.65} & \textbf{0.8883} & \textbf{0.1137} & 52.01 & 0.2369 & 0.7343 & 0.2945 \\
STCD~\cite{xu2025low}                     & \underline{29.36} & \underline{0.8809} & 0.1473 & 42.94 & 0.2014 & 0.6716 & 0.2647 \\
AMNet~\cite{liang2026anymod}              & 27.81 & 0.8790 & \underline{0.1237} & 50.29 & 0.2135 & 0.7545 & 0.2988 \\
\cmidrule(lr){1-8}
DiffIR2VR$^\ast$~\cite{yeh2024diffir2vr}  & 27.11 & 0.8091 & \cellcolor{yellow!40}0.1444 & \underline{68.97} & \cellcolor{yellow!40}\textbf{0.5817} & \underline{0.7911} & \underline{0.4331} \\
SVI$^\ast$~\cite{kwon2025solving}         & 27.83 & 0.7377 & 0.2864 & 42.20 & 0.1826 & 0.4784 & 0.1475 \\
Vision-XL$^\ast$~\cite{kwon2025vision}    & \cellcolor{yellow!40}28.88 & \cellcolor{yellow!40}0.8238 & 0.2196 & 41.37 & 0.1584 & 0.4488 & 0.1314 \\
\textbf{\methodname}$^\ast$               & 24.77 & 0.8232 & 0.1801 & \cellcolor{yellow!40}\textbf{71.28} & \underline{0.4037} & \cellcolor{red!25}\textbf{0.8525} & \cellcolor{red!25}\textbf{0.5110} \\
\midrule
\rowcolor[gray]{0.96}
\multicolumn{8}{c}{SDSD-Outdoor~\cite{wang2021seeing}} \\
StableLLVE~\cite{zhang2021stablellve}     & \underline{31.45} & \underline{0.8533} & \textbf{0.1132} & 39.42 & 0.1952 & 0.5463 & 0.2061 \\
SDSDNet~\cite{wang2021seeing}             & 28.34 & 0.7761 & 0.1817 & 34.98 & 0.1865 & 0.5259 & 0.2280 \\
Retinexformer~\cite{cai2023retinexformer} & \textbf{32.62} & \textbf{0.8769} & 0.1630 & 40.01 & 0.2594 & 0.6112 & 0.3142 \\
STCD~\cite{xu2025low}                     & 27.86 & 0.8074 & 0.2604 & 34.68 & 0.1921 & 0.6266 & 0.2777 \\
AMNet~\cite{liang2026anymod}              & 31.03 & 0.8500 & \underline{0.1172} & 44.00 & 0.2146 & 0.6031 & 0.2690 \\
\cmidrule(lr){1-8}
DiffIR2VR$^\ast$~\cite{yeh2024diffir2vr}  & 27.55 & 0.7255 & 0.2432 & \underline{58.73} & \cellcolor{yellow!40}\textbf{0.5505} & \underline{0.7503} & \underline{0.4529} \\
SVI$^\ast$~\cite{kwon2025solving}         & 28.41 & 0.7999 & \cellcolor{yellow!40}0.1548 & 41.15 & 0.2040 & 0.5521 & 0.2179 \\
Vision-XL$^\ast$~\cite{kwon2025vision}    & \cellcolor{yellow!40}30.70 & \cellcolor{yellow!40}0.8386 & 0.1788 & 32.46 & 0.1950 & 0.4639 & 0.1801 \\
\textbf{\methodname}$^\ast$               & 24.99 & 0.7495 & 0.2864 & \cellcolor{yellow!40}\textbf{63.18} & \underline{0.4258} & \cellcolor{red!25}\textbf{0.8421} & \cellcolor{red!25}\textbf{0.5353} \\
\midrule
\rowcolor[gray]{0.96}
\multicolumn{8}{c}{BVI$^\dagger$~\cite{lin2024bvi}} \\
StableLLVE~\cite{zhang2021stablellve}     & \textbf{29.01} & 0.8258 & 0.2941 & 40.66 & 0.2630 & 0.5865 & 0.3655 \\
SDSDNet~\cite{wang2021seeing}             & 21.68 & 0.6197 & 0.4045 & 36.46 & 0.3031 & 0.5189 & 0.3468 \\
Retinexformer~\cite{cai2023retinexformer} & 26.04 & \textbf{0.8378} & 0.2326 & 49.61 & 0.2958 & 0.7653 & 0.4722 \\
STCD~\cite{xu2025low}                     & 22.74 & 0.7640 & 0.3238 & 35.18 & 0.2115 & 0.6994 & 0.4282 \\
AMNet~\cite{liang2026anymod}              & 25.06 & \underline{0.8322} & 0.2775 & 47.96 & 0.2726 & 0.7600 & 0.4215 \\
\cmidrule(lr){1-8}
DiffIR2VR$^\ast$~\cite{yeh2024diffir2vr}  & 28.29 & 0.8089 & \underline{0.2249} & \underline{61.33} & \cellcolor{yellow!40}\textbf{0.5799} & \underline{0.8193} & \underline{0.5528} \\
SVI$^\ast$~\cite{kwon2025solving}         & 28.17 & 0.6960 & 0.4029 & 42.74 & 0.3013 & 0.5633 & 0.3848 \\
Vision-XL$^\ast$~\cite{kwon2025vision}    & \cellcolor{yellow!40}\underline{28.71} & 0.7838 & 0.2860 & 37.99 & 0.2544 & 0.5792 & 0.3635 \\
\textbf{\methodname}$^\ast$               & 26.67 & \cellcolor{yellow!40}0.8310 & \cellcolor{yellow!40}\textbf{0.2130} & \cellcolor{yellow!40}\textbf{64.00} & \underline{0.4574} & \cellcolor{red!25}\textbf{0.8621} & \cellcolor{red!25}\textbf{0.6227} \\
\bottomrule
\end{tabular}%
}
\end{subtable}%
\hfill
\begin{subtable}[t]{0.497\textwidth}
\centering
\caption{Video super-resolution}
\label{tab:quant_vsr}
\resizebox{\linewidth}{!}{%
\begin{tabular}{l ccc cc cc}
\toprule
\multicolumn{1}{c}{\multirow{2}{*}{Method}} & \multicolumn{3}{c}{Fidelity (FR)} & \multicolumn{2}{c}{Frame Quality (NR)} & \multicolumn{2}{c}{\textbf{Video Quality (NR)}} \\
\cmidrule(lr){2-4} \cmidrule(lr){5-6} \cmidrule(lr){7-8}
& PSNR$\uparrow$ & SSIM$\uparrow$ & LPIPS$\downarrow$ & MUSIQ$\uparrow$ & CLIP-IQA$\uparrow$ & \textbf{FasterVQA}$\uparrow$ & \textbf{DOVER}$\uparrow$ \\
\midrule
\rowcolor[gray]{0.96}
\multicolumn{8}{c}{UDM10~\cite{yi2019progressive}} \\
DOVE~\cite{zheng2025dove}               & \underline{26.52} & \underline{0.7697} & \textbf{0.2709} & 61.11 & 0.5011 & \underline{0.8155} & \underline{0.5664} \\
FlashVSR-Full~\cite{zhuang2026flashvsr} & 23.58 & 0.6993 & 0.2915 & \textbf{65.84} & \underline{0.5016} & 0.7899 & 0.5317 \\
SparkVSR~\cite{yu2026sparkvsr}          & \textbf{26.62} & \textbf{0.7756} & \underline{0.2830} & 55.79 & 0.4303 & 0.7535 & 0.5494 \\
\cmidrule(lr){1-8}
DiffIR2VR$^\ast$~\cite{yeh2024diffir2vr} & \cellcolor{yellow!40}24.21 & 0.6306 & 0.4781 & 48.06 & \cellcolor{yellow!40}\textbf{0.5696} & 0.5614 & 0.2974 \\
SVI$^\ast$~\cite{kwon2025solving}        & 23.20 & 0.5328 & 0.6331 & 23.74 & 0.2217 & 0.1697 & 0.0720 \\
Vision-XL$^\ast$~\cite{kwon2025vision}   & 24.17 & \cellcolor{yellow!40}0.6434 & 0.5572 & 18.36 & 0.1537 & 0.1200 & 0.0587 \\
\textbf{\methodname}$^\ast$              & 21.63 & 0.6371 & \cellcolor{yellow!40}0.3453 & \cellcolor{yellow!40}\underline{61.28} & 0.4751 & \cellcolor{red!25}\textbf{0.8301} & \cellcolor{red!25}\textbf{0.6158} \\
\midrule
\rowcolor[gray]{0.96}
\multicolumn{8}{c}{SPMCS~\cite{tao2017detail}} \\
DOVE~\cite{zheng2025dove}               & \textbf{23.08} & \underline{0.6190} & \textbf{0.2887} & \underline{69.11} & \underline{0.5708} & 0.7227 & \textbf{0.4858} \\
FlashVSR-Full~\cite{zhuang2026flashvsr} & 21.39 & 0.5403 & \underline{0.3015} & \textbf{69.48} & 0.4738 & \textbf{0.7306} & 0.4701 \\
SparkVSR~\cite{yu2026sparkvsr}          & \underline{23.04} & \textbf{0.6237} & 0.3139 & 65.53 & 0.4937 & 0.6791 & 0.4300 \\
\cmidrule(lr){1-8}
DiffIR2VR$^\ast$~\cite{yeh2024diffir2vr} & 21.69 & 0.5070 & 0.4236 & \cellcolor{yellow!40}63.49 & \cellcolor{yellow!40}\textbf{0.6501} & 0.6632 & 0.3656 \\
SVI$^\ast$~\cite{kwon2025solving}        & 21.61 & 0.4850 & 0.6430 & 27.19 & 0.2253 & 0.2135 & 0.0983 \\
Vision-XL$^\ast$~\cite{kwon2025vision}   & \cellcolor{yellow!40}22.10 & \cellcolor{yellow!40}0.5310 & 0.6711 & 20.72 & 0.1832 & 0.1133 & 0.0726 \\
\textbf{\methodname}$^\ast$              & 18.49 & 0.4676 & \cellcolor{yellow!40}0.3921 & 63.01 & 0.5051 & \cellcolor{red!25}\underline{0.7278} & \cellcolor{red!25}\underline{0.4766} \\
\midrule
\rowcolor[gray]{0.96}
\multicolumn{8}{c}{YouHQ40~\cite{zhou2024upscale}} \\
DOVE~\cite{zheng2025dove}               & \textbf{24.44} & \textbf{0.6807} & \underline{0.2950} & 61.03 & 0.4867 & \underline{0.8477} & \textbf{0.7020} \\
FlashVSR-Full~\cite{zhuang2026flashvsr} & 22.09 & 0.5912 & \textbf{0.2894} & \textbf{68.69} & \underline{0.5043} & \textbf{0.8655} & \underline{0.6783} \\
SparkVSR~\cite{yu2026sparkvsr}          & \underline{24.35} & \underline{0.6787} & 0.3272 & 55.41 & 0.4269 & 0.8075 & 0.6694 \\
\cmidrule(lr){1-8}
DiffIR2VR$^\ast$~\cite{yeh2024diffir2vr} & 22.85 & 0.5506 & 0.4142 & \cellcolor{yellow!40}\underline{62.23} & \cellcolor{yellow!40}\textbf{0.6147} & 0.7439 & 0.5574 \\
SVI$^\ast$~\cite{kwon2025solving}        & \cellcolor{yellow!40}23.39 & 0.5885 & 0.5616 & 24.23 & 0.2468 & 0.2374 & 0.2730 \\
Vision-XL$^\ast$~\cite{kwon2025vision}   & 23.36 & \cellcolor{yellow!40}0.6029 & 0.5741 & 20.12 & 0.1984 & 0.1480 & 0.2354 \\
\textbf{\methodname}$^\ast$              & 21.05 & 0.5787 & \cellcolor{yellow!40}0.3875 & 53.37 & 0.4321 & \cellcolor{red!25}0.8197 & \cellcolor{red!25}0.6759 \\
\midrule
\rowcolor[gray]{0.96}
\multicolumn{8}{c}{RealVSR~\cite{yang2021real}} \\
DOVE~\cite{zheng2025dove}               & \underline{22.32} & 0.7301 & \underline{0.1850} & 71.69 & 0.5207 & \textbf{0.7929} & 0.6150 \\
FlashVSR-Full~\cite{zhuang2026flashvsr} & 19.62 & 0.5561 & 0.2316 & 71.12 & 0.3927 & 0.7501 & 0.5270 \\
SparkVSR~\cite{yu2026sparkvsr}          & 22.00 & 0.7222 & \textbf{0.1809} & \underline{71.84} & \underline{0.5407} & \underline{0.7861} & \underline{0.6180} \\
\cmidrule(lr){1-8}
DiffIR2VR$^\ast$~\cite{yeh2024diffir2vr} & 21.99 & 0.6568 & \cellcolor{yellow!40}0.2059 & 69.59 & 0.4766 & 0.7128 & 0.5001 \\
SVI$^\ast$~\cite{kwon2025solving}        & \cellcolor{yellow!40}\textbf{23.11} & \cellcolor{yellow!40}\textbf{0.7593} & 0.2920 & 49.54 & 0.4121 & 0.4841 & 0.3604 \\
Vision-XL$^\ast$~\cite{kwon2025vision}   & \cellcolor{yellow!40}\textbf{23.11} & \underline{0.7439} & 0.3470 & 45.52 & 0.3864 & 0.4857 & 0.3621 \\
\textbf{\methodname}$^\ast$              & 16.35 & 0.5557 & 0.3016 & \cellcolor{yellow!40}\textbf{73.84} & \cellcolor{yellow!40}\textbf{0.5824} & \cellcolor{red!25}0.7650 & \cellcolor{red!25}\textbf{0.6514} \\
\bottomrule
\end{tabular}%
}
\end{subtable}
\end{table*}

\subsection{Experimental Setup}
\label{sec:exp_setup}

\noindent\textbf{Datasets.}
We evaluate LLVE performance on BVI-RLV~\cite{lin2024bvi}, SDSD-Indoor, and SDSD-Outdoor~\cite{wang2021seeing}. BVI-RLV contains over 30K fully registered frame pairs from 40 scenes at $1920\times1080$, captured at 10\% and 20\% of normal lighting. We use the more challenging, darker 10\% condition. SDSD provides 150 video pairs at $1920\times1080$ (70 indoor, 80 outdoor), aligned with a mechatronic system that repeats each camera trajectory in low- and normal-light conditions. Since our method is zero-shot, we evaluate directly on official test sets where specified. 

To evaluate VSR performance, we use UDM10~\cite{yi2019progressive} (10 sequences at 720p), SPMCS~\cite{tao2017detail} (30 sequences of 31 frames), and YouHQ40~\cite{zhou2024upscale} (40 clips of about 32 frames), all at $\times4$, and RealVSR~\cite{yang2021real}, which contains real low- and high-resolution pairs captured with two smartphone cameras of different focal lengths at $\times2$. \methodname is not trained on any of these datasets.

\noindent\textbf{Baselines.} 
Our primary baselines are zero-shot methods that restore videos using pretrained image diffusion models. SVI~\cite{kwon2025solving} and VISION-XL~\cite{kwon2025vision} use batch-consistent sampling in pixel and latent space, respectively, and DiffIR2VR-Zero~\cite{yeh2024diffir2vr} uses latent warping and token merging. 

For LLVE, we also compare against five supervised methods. Retinexformer~\cite{cai2023retinexformer} is a single-image Retinex transformer applied per frame, and StableLLVE~\cite{zhang2021stablellve} learns temporal consistency from single images through synthesized optical flow. SDSDNet~\cite{wang2021seeing} performs Retinex-style video enhancement and aligns neighboring frames with deformable convolutions. STCD~\cite{xu2025low} performs video Retinex decomposition with cross-frame consistency constraints, and AMNet~\cite{liang2026anymod} is a multimodal video enhancement model that also runs without auxiliary modalities.

For VSR, we compare against three supervised video diffusion models in addition to the aforementioned zero-shot methods. DOVE~\cite{zheng2025dove} and FlashVSR~\cite{zhuang2026flashvsr} are one-step models fine-tuned from CogVideoX~\cite{yang2025cogvideox} and distilled from Wan2.1~\cite{wan2025wan}, respectively. SparkVSR~\cite{yu2026sparkvsr} propagates sparse high-resolution keyframes using CogVideoX1.5-5B. Results of supervised VSR methods are taken from~\cite{yu2026sparkvsr}.

\noindent\textbf{Metrics.}
We report full-reference and no-reference metrics at the frame and video level. We measure fidelity using PSNR, SSIM~\cite{wang2004image}, and LPIPS~\cite{zhang2018unreasonable}. These metrics can penalize perceptually plausible changes in brightness, contrast, and texture. In the LLVE datasets, the ground truth also differs from the low-light input in illumination and color because of changes in capture conditions, which a zero-shot method cannot infer from the input. For LLVE, we therefore match the global histogram of each output frame to the ground truth before computing full-reference metrics, applying the same procedure to all methods, including supervised ones. We omit this step for VSR, where input and ground truth share the same illumination. We further measure per-frame perceptual quality using two no-reference metrics, MUSIQ~\cite{ke2021musiq} and CLIP-IQA~\cite{wang2023exploring}. Since all frame-level metrics are computed per frame and averaged, they do not reflect temporal artifacts such as flicker. To assess quality at the video level, we use two no-reference video quality assessment models, FasterVQA~\cite{wu2023neighbourhood} and DOVER~\cite{wu2023exploring}, which account for spatio-temporal characteristics.

\begin{figure*}[t!]
    \centering
    \begin{subfigure}{0.9\linewidth}
        \centering
        \includegraphics[width=\linewidth]{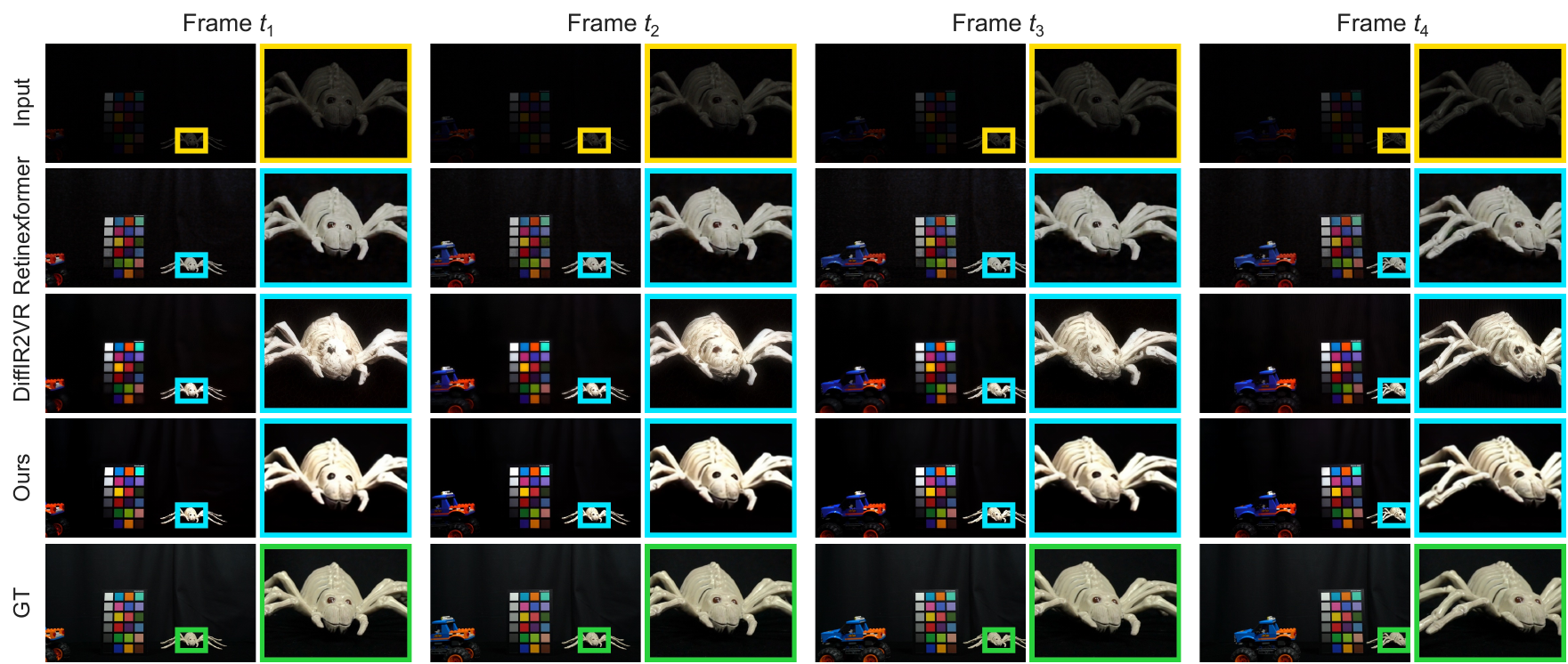}
        \caption{\textbf{LLVE temporal comparison} on BVI \texttt{S01\_colour\_chart} at four equally spaced time steps $t_1$--$t_4$ spanning the sequence. We show Retinexformer and DiffIR2VR, which achieve the best video quality among supervised and zero-shot baselines, respectively.}
        \label{fig:llve_temporal}
    \end{subfigure}

    \vspace{0.5em}

    \begin{subfigure}{0.9\linewidth}
        \centering
        \includegraphics[width=\linewidth]{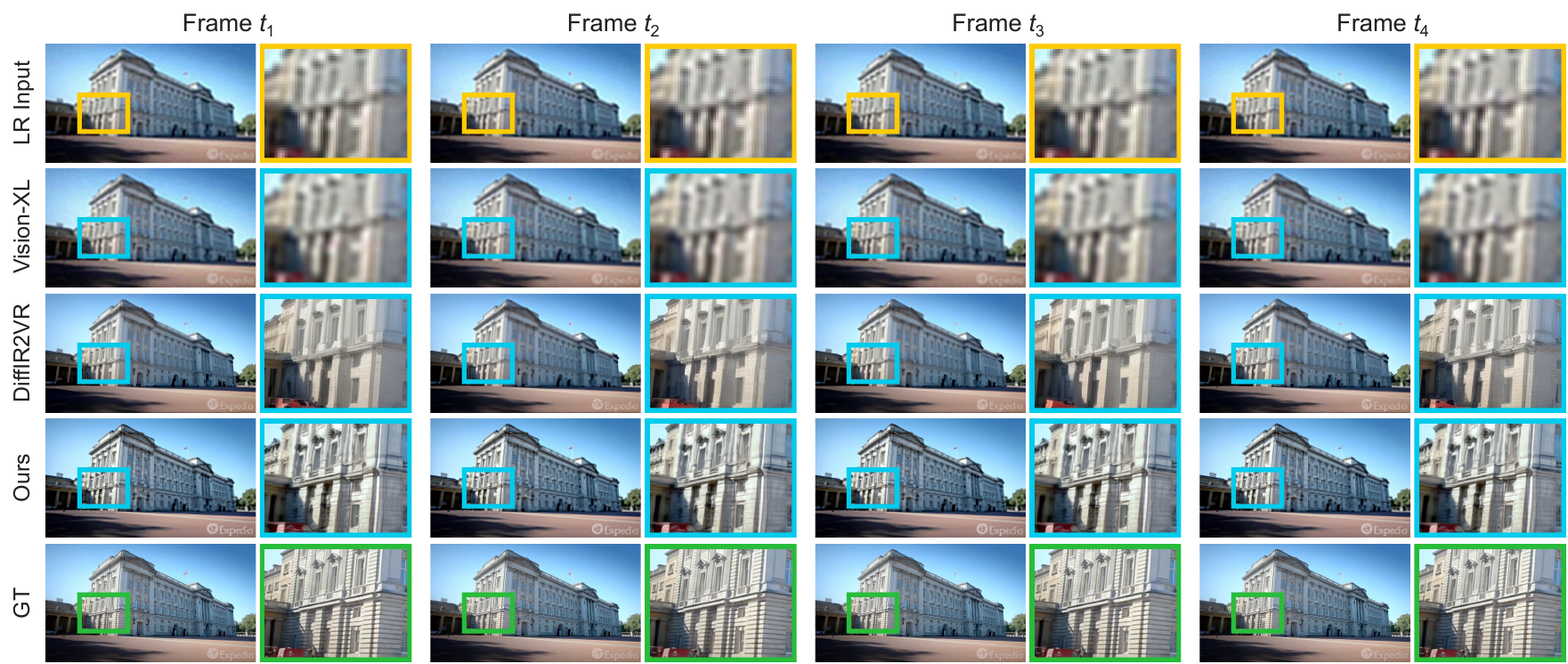}
        \caption{\textbf{VSR temporal comparison} on SPMCS \texttt{LDVTG\_022} at four equally spaced time steps $t_1$--$t_4$ (frames 1, 11, 21, 31).}
        \label{fig:vsr_temporal}
    \end{subfigure}

    \caption{\textbf{Temporal comparisons for LLVE and VSR.} 
    (a) Low-light video enhancement on BVI.
    (b) Video super-resolution on SPMCS.
    The zoom-in to the right of each frame shows the boxed region.
    See the supplementary material for comparisons with all baselines.}
    \label{fig:temporal_comparison}
\end{figure*}
\noindent\textbf{Implementation details.}
For scene optimization, we use $N_{static}=10$K, $N_{recon}=15$K, $M=20$K, and $P=2$K iterations, yielding three refinement cycles. 

Keyframes are enhanced with FLUX.2 [dev]~\cite{flux-2-2025} using 50 sampling steps. We chose FLUX.2 [klein] 4B~\cite{flux-2-2025} as the backbone for \modelname due to its strong conditioning capabilities and distillation for efficient inference. These properties make it well suited for transferring appearance information from reference images with low inference overhead. The VAE-encoded degraded rendering replaces the noisy latent tokens, the reference image is provided as conditioning tokens, and the model predicts the restored image in a single step. We train rank-64 LoRA~\cite{hu2021lora} adapters in the transformer blocks for 50K iterations with batch size 4, using AdamW~\cite{loshchilov2017decoupled} with a learning rate of $5\times10^{-6}$ and weight decay of 0.1. All experiments run on 2 NVIDIA H200 GPUs.

\subsection{Quantitative Results}
\label{sec:quantitative}

\noindent\textbf{LLVE.}
Table~\ref{tab:quant_llve} reports quantitative results on SDSD (Indoor/Outdoor) and BVI. \methodname achieves the best FasterVQA and DOVER on all three datasets, outperforming both supervised and zero-shot baselines. Supervised methods obtain higher PSNR and SSIM on SDSD, on which they were trained. On BVI, which is evaluated out-of-domain, \methodname achieves competitive SSIM and LPIPS among all methods, including against supervised methods. DiffIR2VR obtains the highest CLIP-IQA on every dataset because its outputs are sharp, but much of this detail is hallucinated and changes from frame to frame (see Fig.~\ref{fig:temporal_comparison}). Accordingly, it scores lower than \methodname on SSIM and on both video quality metrics on every dataset. More broadly, the methods with the highest PSNR score lower on the no-reference metrics, while those with the best perceptual and video quality score lower on PSNR. This perception-distortion trade-off is well known for ill-posed restoration~\cite{blau2018perception}, and it is noteworthy that PSNR alone does not capture the perceptual and video-level quality that the video metrics reward.

\noindent\textbf{VSR.}
Table~\ref{tab:quant_vsr} reports quantitative results on UDM10, SPMCS, YouHQ40, and RealVSR. Among zero-shot methods, \methodname achieves the best FasterVQA and DOVER on all four datasets. It also outperforms the supervised methods on both video quality metrics on UDM10. On RealVSR, it achieves the best DOVER, MUSIQ, and CLIP-IQA among all methods. While supervised methods, which are trained specifically for super-resolution, obtain higher fidelity scores on UDM10, SPMCS, and YouHQ40, the qualitative results in Sec.~\ref{sec:qualitative} favor \methodname.

\subsection{Qualitative Results}
\label{sec:qualitative}

Fig.~\ref{fig:qualitative_single} compares restored results for a low-light frame and a low-resolution frame. \methodname produces well-exposed and sharp results in both cases. DiffIR2VR produces sharp details but introduces fine textures that are not present in the scene, while VISION-XL leaves the frames blurry. In Fig.~\ref{fig:llve_single}, Retinexformer, which is trained on paired low-light data, preserves fidelity but produces blurry results. To examine temporal behavior, Fig.~\ref{fig:temporal_comparison} shows four equally spaced frames from the restored videos. \methodname produces details that remain consistent across frames, whereas the details generated by DiffIR2VR on the spider and buildings vary noticeably over time. More examples are provided in Supplementary.

\subsection{Ablation Study}
\label{sec:ablation}
\begin{table}[t]
    \centering
    \caption{
    \textbf{Ablation study on model components.}
    We evaluate the contribution of scene modeling and reference-guided generative prior injection (GPI) on quantitative performance on the SDSD-Outdoor dataset.
    Each of the first two rows disables one component, and the last row is the full \methodname model.
    \vspace{-5pt}
    }
    \renewcommand{\arraystretch}{1.1}
    \setlength{\tabcolsep}{6pt}
    \resizebox{\columnwidth}{!}{
    \begin{tabular}{cccccc}
    \toprule
    \multicolumn{2}{c}{\textbf{Component Enabled}}
    & \multirow{2}{*}{\textbf{MUSIQ}$\uparrow$}
    & \multirow{2}{*}{\textbf{CLIPIQA}$\uparrow$}
    & \multirow{2}{*}{\textbf{FasterVQA}$\uparrow$}
    & \multirow{2}{*}{\textbf{DOVER}$\uparrow$} \\
    Scene Modeling & GPI & & & & \\
    \midrule
    \checkmark & \xmark     & 43.38 & 0.2615 & 0.7659 & 0.4107 \\
    \xmark     & \checkmark & 52.75 & 0.2894 & 0.8168 & 0.4682 \\
    \checkmark & \checkmark & \textbf{63.18} & \textbf{0.4258} & \textbf{0.8421} & \textbf{0.5353} \\
    \bottomrule
    \end{tabular}
    }
    \label{tab:ablation}
\end{table}

\begin{figure}[t!]
  \centering
  \begin{subfigure}{0.49\linewidth}
       \includegraphics[width=\linewidth]{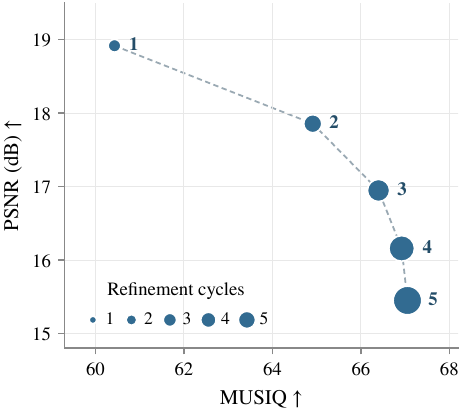}
       \caption{
        MUSIQ vs PSNR}
       \label{fig:psnr_v_musiq_refinement}
  \end{subfigure}%
  \begin{subfigure}{0.49\linewidth}
       \includegraphics[width=\linewidth]{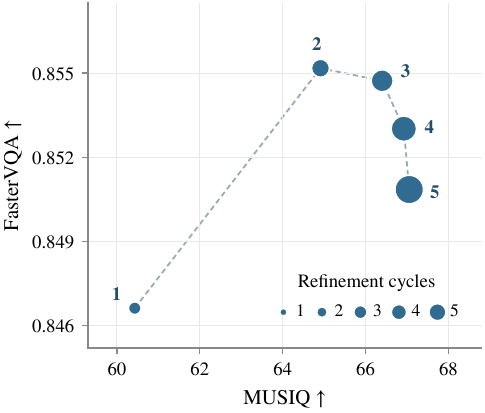}
       \caption{
        MUSIQ vs FasterVQA}
       \label{fig:musiq_v_fastervqa_refinement}
    \end{subfigure}
    \caption{\textbf{Ablation study on number of refinement steps.} Increasing the number of refinement steps improves per-frame visual quality (MUSIQ) while sacrificing fidelity (PSNR). However, over-refinement degrades video-level quality (FasterVQA) despite improvement in per-frame quality.}
    \label{fig:refinement}
\end{figure}
We study the contribution of the two main components of \methodname, scene modeling and generative prior injection, to the final video quality. To capture the effect of scene modeling, we evaluate restored videos rendered from the scene model at the end of Stage 1 in Algorithm~\ref{alg:reference_guided_nvs}, i.e., without \modelname (Table~\ref{tab:ablation}, row 1). To isolate the effect of GPI, we retrained \modelname on low-quality frames as-is, i.e., without scene modeling artifacts (see Fig.~\ref{fig:gpi_training}). Then, we applied the refinement step in Algorithm~\ref{alg:reference_guided_nvs} once directly on input frames using enhanced keyframes \(\{\hat{X}_k\}_{k\in\mathcal{K}}\). Quantitative results of this model are shown in row 2 of Table~\ref{tab:ablation}. Finally, row 3 of Table~\ref{tab:ablation} contains the results of \methodname. We observe that generative prior injection substantially improves video quality compared to only applying scene modeling, particularly since scene modeling alone does not significantly restore the input video. However, combining both, as in \methodname, achieves the highest overall quality both framewise and at the video level.

In addition, by increasing the total scene optimization steps \(M\), and repeating restoration every \(P=2\)K steps, we can vary the number of refinement cycles that use GPI. Fig.~\ref{fig:refinement} shows the joint variation of PSNR (fidelity), MUSIQ (per-frame perceptual quality), and FasterVQA (video-level quality) with the number of refinement cycles. We observe that using more refinement cycles increases generative behavior, as evidenced by an increase in MUSIQ and a decrease in PSNR. However, despite the increase in MUSIQ, FasterVQA increases up to 2 cycles, then degrades. This indicates that ``over-refinement'' leads to a loss in video-level quality despite maintaining per-frame quality.

\section{Discussion and Conclusion}

We presented \methodname, which formulates video restoration as scene reconstruction and rendering, transferring image generative priors to video through a shared scene representation. By enhancing only sparse keyframes and propagating their appearance into the scene with a one-step reference-guided model, \methodname benefits from strong image priors without expensive per-frame generation or video-specific training. The same pipeline handles LLVE and VSR by changing only the initial restoration and fine-tuning data, achieving the best video quality among zero-shot methods and outperforming supervised methods on low-light benchmarks.

Nevertheless, \methodname has several limitations. Camera poses estimated from initially restored frames can be unreliable under extreme degradation or when the camera barely moves, which harms scene reconstruction. \methodname also assumes each video depicts a single scene, so edited videos with scene cuts must first be split into clips. As a per-scene optimization approach, it is slower than feed-forward restoration networks. Future work includes feed-forward scene reconstruction to reduce runtime and selecting keyframes based on scene coverage rather than fixed intervals or codec structure.
\section*{LLM Usage Statement}
\label{sec:llm_statement}

\noindent\textbf{Writing.}
Claude (Anthropic) and ChatGPT (OpenAI) were used to edit the manuscript for grammar, wording, and to check consistency of terminology. The authors wrote the original text, and all technical content, experimental design, results, and conclusions are the authors' own and were verified by the authors.

\noindent\textbf{Figures.}
Claude (Anthropic) and ChatGPT (OpenAI) were used to assist with figure alignment and automated zoom-in operations. The authors provided all figure content, selected the regions and zoom levels, and performed the final edits. The authors specified the data and layout of Figure \ref{fig:refinement}, and the code to plot it was implemented by the agents.

\noindent\textbf{Code.}
Claude (Anthropic) and ChatGPT (OpenAI) were used to implement parts of the code (approx. 50\%). When used, detailed implementation specifics were provided to the agent, sometimes with relevant code snippets. All algorithms were conceptualized by authors and partially implemented by the coding agents.

{
    \small
    \bibliographystyle{ieeenat_fullname}
    \bibliography{main}
}

\clearpage
\setcounter{page}{1}
\maketitlesupplementary
\label{sec:supplementary}

\begin{figure*}[b!]
  \centering
   \includegraphics[width=\linewidth]{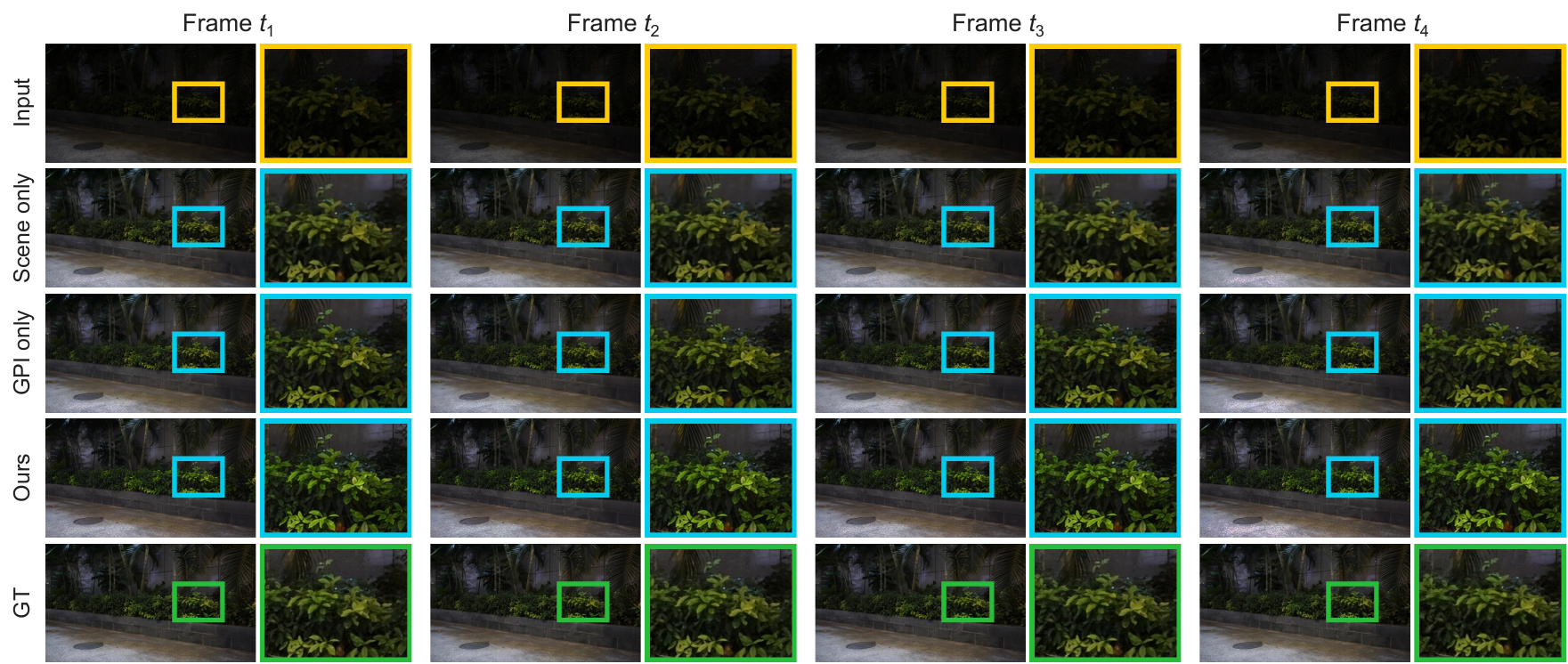}
   \caption{
    \textbf{Qualitative results on ablation study} on SDSD Outdoor \texttt{pair36} at four equally spaced time steps $t_1$--$t_4$ (frames 1, 11, 20, and 30). ``Scene only'' shows the video rendered from the scene model after only the reconstruction stage of Algorithm~\ref{alg:reference_guided_nvs}, without \modelname. ``GPI only'' uses \modelname to refine individual frames without 3D NVS optimization. ``Ours'' is the full \methodname with both scene modeling and generative prior injection. ``Scene only'' remains blurry, since its output depends solely on the initial enhancement. ``GPI only'' produces sharper frames, but the improvements are not temporally consistent. The inconsistency is subtle in individual frames but becomes more noticeable during playback (see the supplementary video). In contrast, \methodname produces results that are both sharp and temporally consistent, benefiting from both scene modeling and generative prior injection.}
   \label{fig:ablation}
\end{figure*}

\vspace{1em}

\section{Qualitative Ablation Study}
\label{sec:supp_ablation}

We provide a qualitative comparison for the ablation study in Sec.~\ref{sec:ablation} of the main paper. ``Scene only'' renders the restored video from the scene model at the end of the reconstruction stage of Algorithm~\ref{alg:reference_guided_nvs}, without \modelname. To isolate the effect of generative prior injection from scene modeling, ``GPI only'' uses a separate version of \modelname trained without scene modeling artifacts, where the degraded frames are used directly as the low-quality inputs during triplet construction instead of renderings from a fitted 3DGS model. At inference, the keyframes are enhanced as usual, and each initially restored frame is then refined by \modelname independently, conditioned on the nearest enhanced keyframe.

As shown in Fig.~\ref{fig:ablation}, ``Scene only'' is temporally stable but blurry, since it does not go beyond the initial enhancement. ``GPI only'' recovers sharper details, but because each frame is refined independently, these details are inconsistent over time. This is subtle in individual frames but noticeable during playback. By contrast, \methodname produces results that are both sharp and temporally consistent, in line with Table~\ref{tab:ablation}. The corresponding videos are included in the supplementary material.
\section{Text Prompts}
\label{sec:supp_prompts}
To generatively enhance keyframes, we ran 50-step inference using off-the-shelf FLUX.2 [dev]~\cite{flux-2-2025}, with the initially-enhanced I-frame as conditioning input and the text prompt. The following text prompt was provided to FLUX:

``\texttt{Repair and enhance this image while preserving the original scene geometry, viewpoint, and composition. Remove visible noises, warped boundaries, and fill any missing regions with content that naturally continues the scene. Match perspective, depth of field, lighting direction, and color grading. Maintain photorealistic quality throughout the entire image.}''

The same prompt was used for both LLVE and VSR tasks.

Since \modelname was finetuned from FLUX.2 [klein], we supplied it an empty text prompt (``''). We emphasize that the role of FLUX.2 in \modelname was only to initialize weights, not to perform any generative restoration.

\section{Additional Qualitative Results}
\label{sec:supp_qual}

\begin{figure*}[t]
  \centering
   \includegraphics[width=0.95\linewidth]{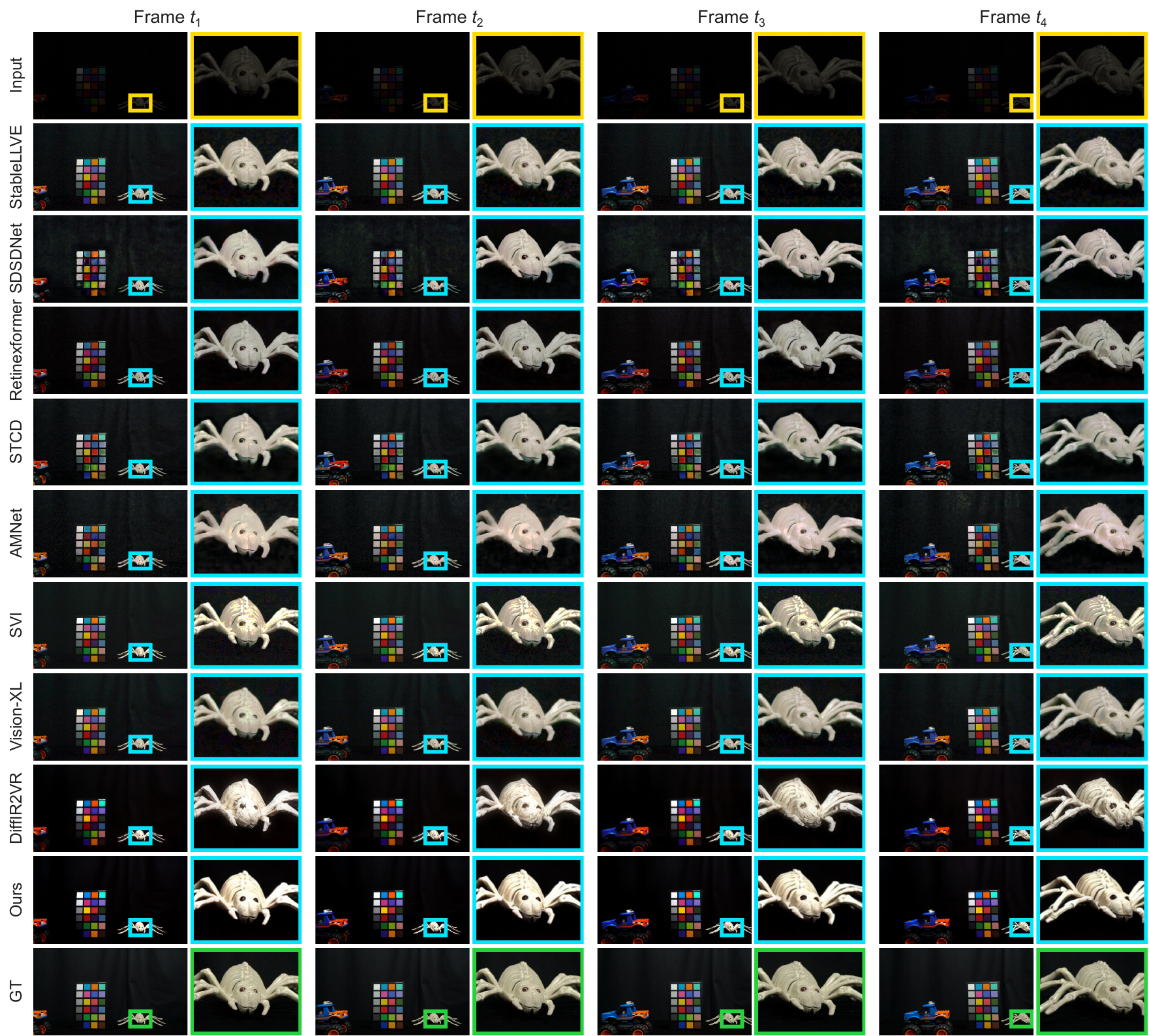}
   \caption{
    \textbf{Full baseline comparison with all baselines for the scenes in Fig.~\ref{fig:llve_temporal}}. LLVE temporal comparison on BVI \texttt{S01\_colour\_chart} at four equally spaced time steps t1–t4 (frames 1, 83, 166, and 248). Supervised methods: StableLLVE, SDSDNet, Retinexformer, STCD, and AMNet; zero-shot methods: SVI, Vision-XL, DiffIR2VR, and Ours - \methodname. The zoomed-in regions track a spider as the camera pans. Supervised methods brighten the scene but fail to recover sharp details on the spider. DiffIR2VR produces the sharpest baseline result but introduces hallucinated surface textures not present in the ground truth, with these artifacts also varying across frames. SVI and Vision-XL suffer from oversaturation. In contrast, \methodname recovers clean edges along the spider's body and legs while maintaining temporal consistency across all four frames.}
   \label{fig:llve_supp1}
\end{figure*}

\begin{figure*}[t]
  \centering
   \includegraphics[width=0.95\linewidth]{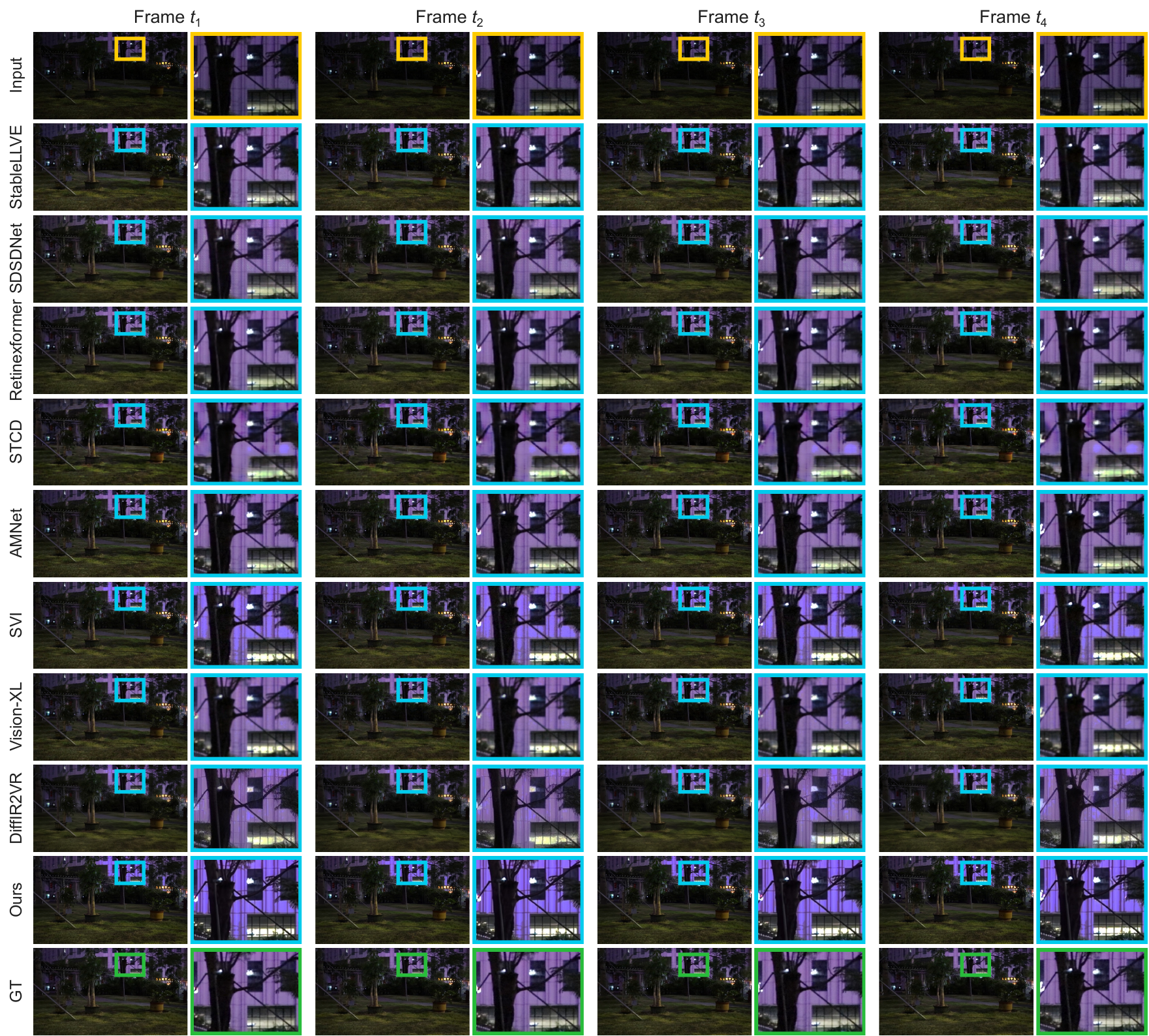}
   \caption{
    \textbf{LLVE temporal comparison} with all baselines on SDSD Outdoor pair 49 at four equally spaced time steps $t_1$--$t_4$ (frames 1, 11, 20, and 30). Supervised methods: StableLLVE, SDSDNet, Retinexformer, STCD, and AMNet; zero-shot methods: SVI, Vision-XL, DiffIR2VR, and Ours - \methodname. The boxes indicate the input (yellow), restored output (cyan), and ground truth (green). The zoomed-in regions show the building facade behind the tree. The supervised methods perform reasonably well, benefiting from being trained on the same SDSD training set, although STCD still exhibits blotchy color artifacts on the building facade. Among the zero-shot methods, SVI and Vision-XL produce blurry and noisy results, while DiffIR2VR introduces blotchy artifacts and hallucinates non-orthogonal patterns on the building facade. In contrast, \methodname faithfully restores the sharp grid pattern on the building facade, closely matching the ground truth with clean, well-defined edges across all frames.}
   \label{fig:llve_supp2}
\end{figure*}
\begin{figure*}[ht!]
  \centering
   \includegraphics[width=\linewidth]{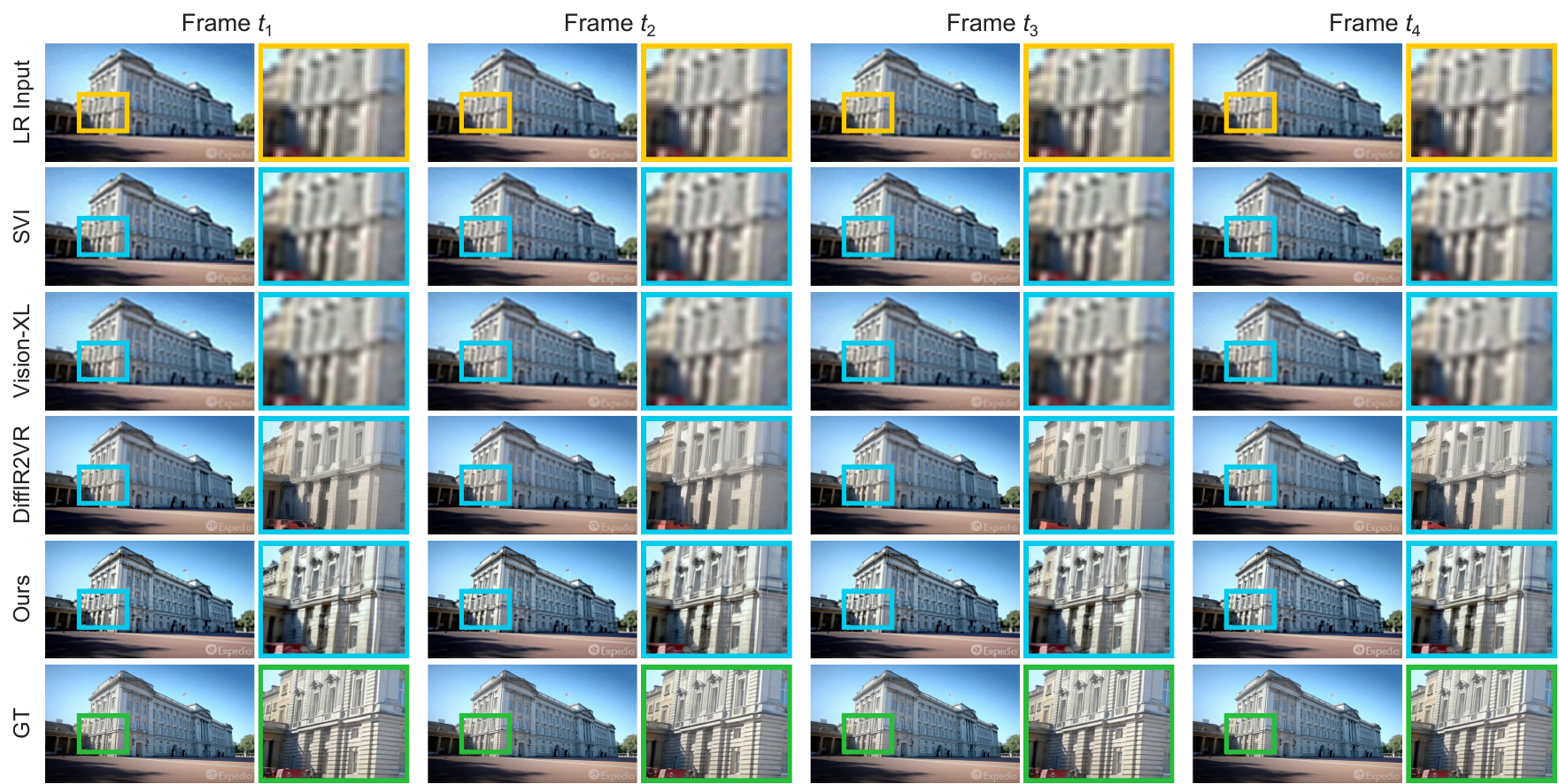}
   \caption{
    \textbf{Full zero-shot baseline comparison for the scenes shown in Fig.~\ref{fig:vsr_temporal}.}. \textbf{VSR temporal comparison} on SPMCS \texttt{LDVTG\_022} at four equally spaced time steps $t_1$--$t_4$ (frames 1, 11, 21, and 31). The zoomed-in regions highlight the building facade. SVI and Vision-XL remain nearly as blurry as the LR input. DiffIR2VR produces sharper results but hallucinates irregular window and column structures that do not align with the ground truth. In contrast, \methodname accurately recovers the window columns and facade ornaments at their correct locations while maintaining temporal consistency across all four frames.}
   \label{fig:vsr_supp1}
\end{figure*}

\begin{figure*}[ht!]
  \centering
   \includegraphics[width=\linewidth]{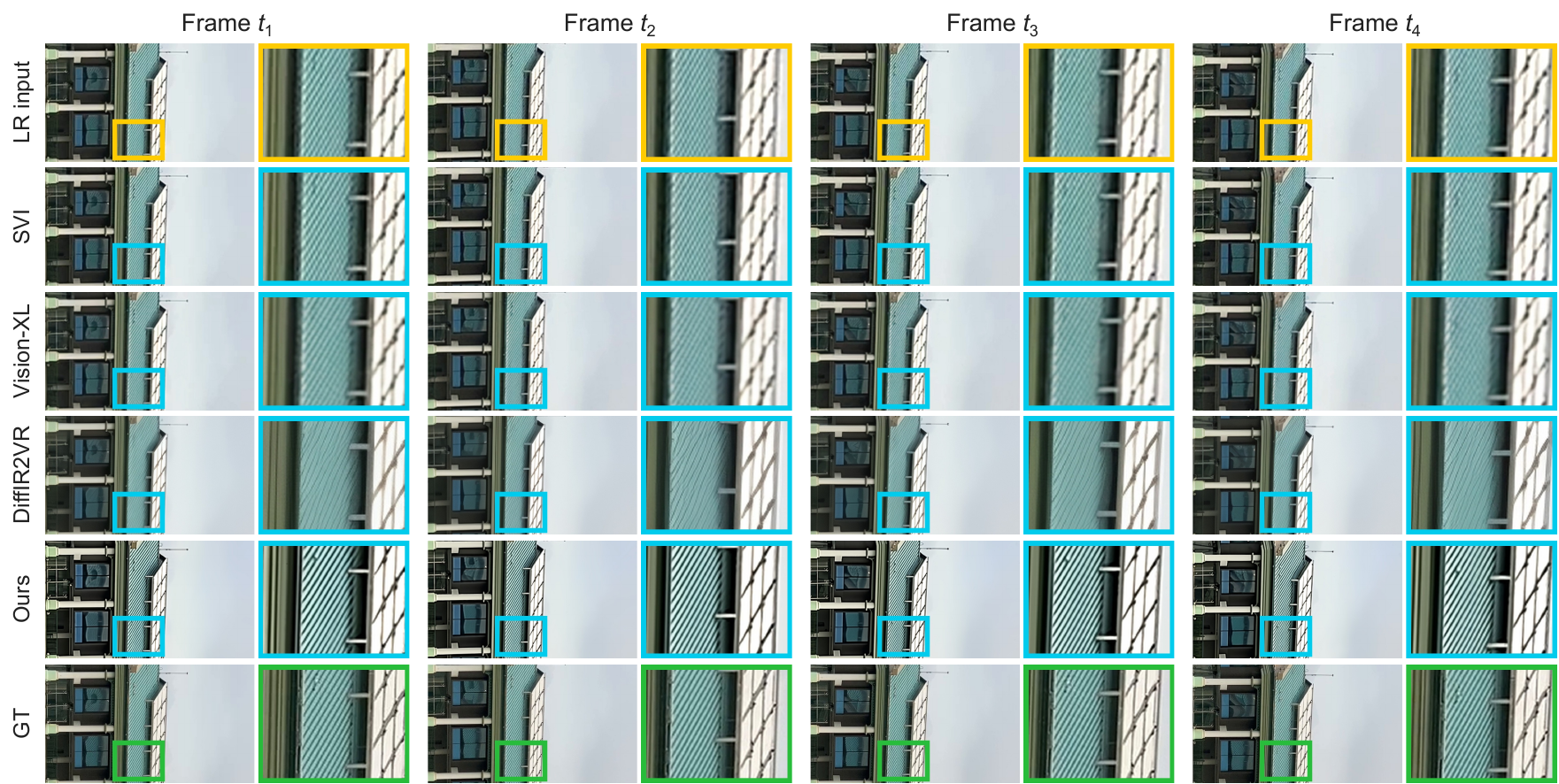}
   \caption{
    \textbf{VSR temporal comparison} on RealVSR \texttt{044} at four equally spaced time steps, $t_1$--$t_4$ (frames 1, 11, 21, and 31). The zoomed-in regions highlight the black-and-white grid pattern and diagonal stripes on the side of the building. SVI and Vision-XL fail to resolve either pattern, producing blurred details. DiffIR2VR partially recovers the checkerboard pattern but hallucinates the diagonal stripes. In contrast, \methodname faithfully reconstructs the diagonal stripe pattern in agreement with the ground truth while also restoring the checkerboard pattern with sharp details.}
   \label{fig:vsr_supp2}
\end{figure*}

\begin{figure*}[t!]
  \centering
   \includegraphics[width=\linewidth]{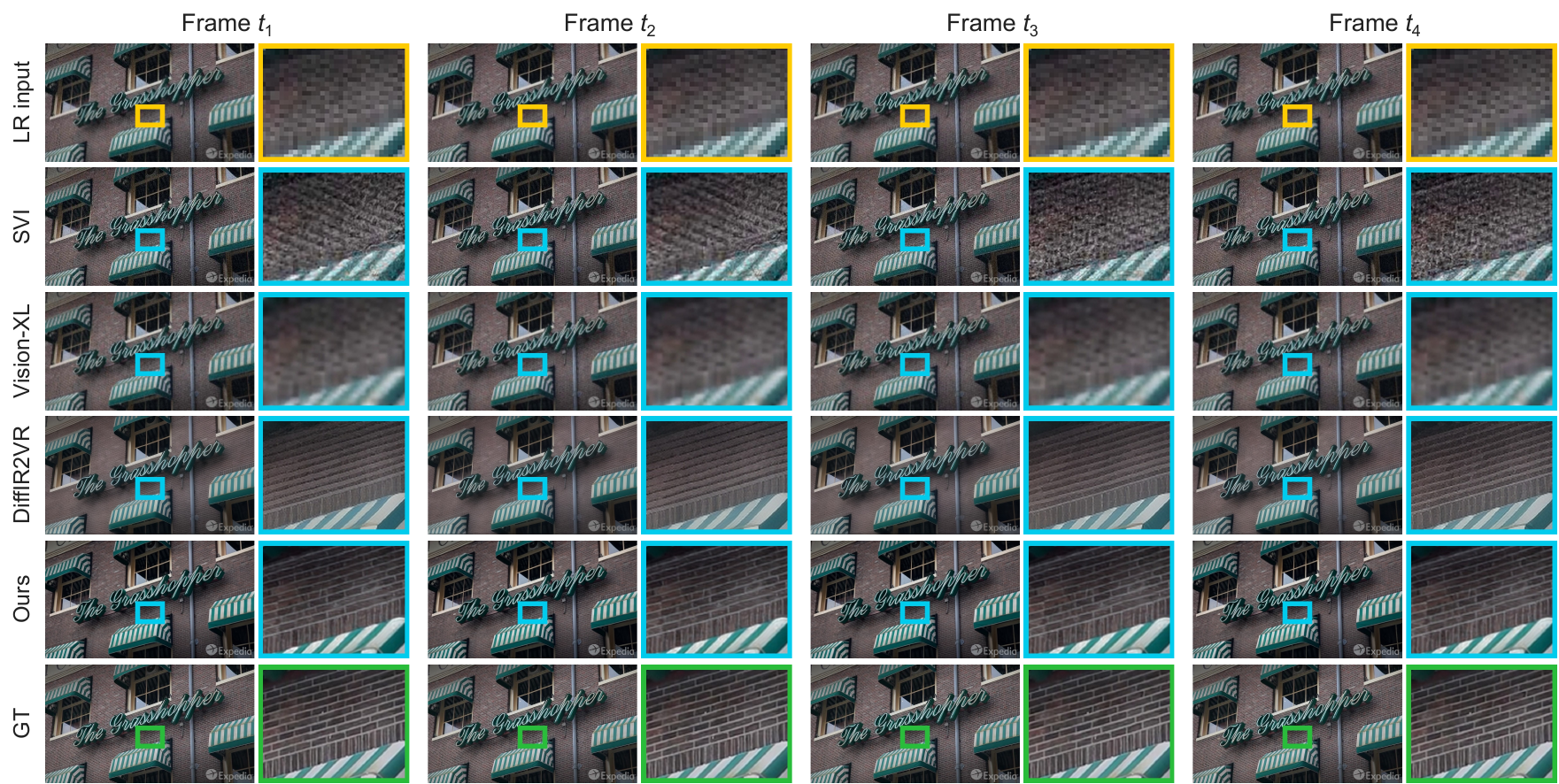}
   \caption{
    \textbf{VSR temporal comparison} on SPMCS \texttt{AMVTG\_004} at four equally spaced time steps $t_1$--$t_4$ (frames 1, 11, 21, and 31). The zoomed-in regions highlight the brick wall texture. SVI introduces high-frequency noise rather than recovering the brick texture, while Vision-XL remains blurry. DiffIR2VR generates sharper details but hallucinates an incorrect pattern instead of recovering the actual brick courses. In contrast, \methodname accurately reconstructs the brick courses and mortar lines, closely matching the ground truth.}
   \label{fig:vsr_supp3}
\end{figure*}

\begin{figure*}[t!]
  \centering
   \includegraphics[width=\linewidth]{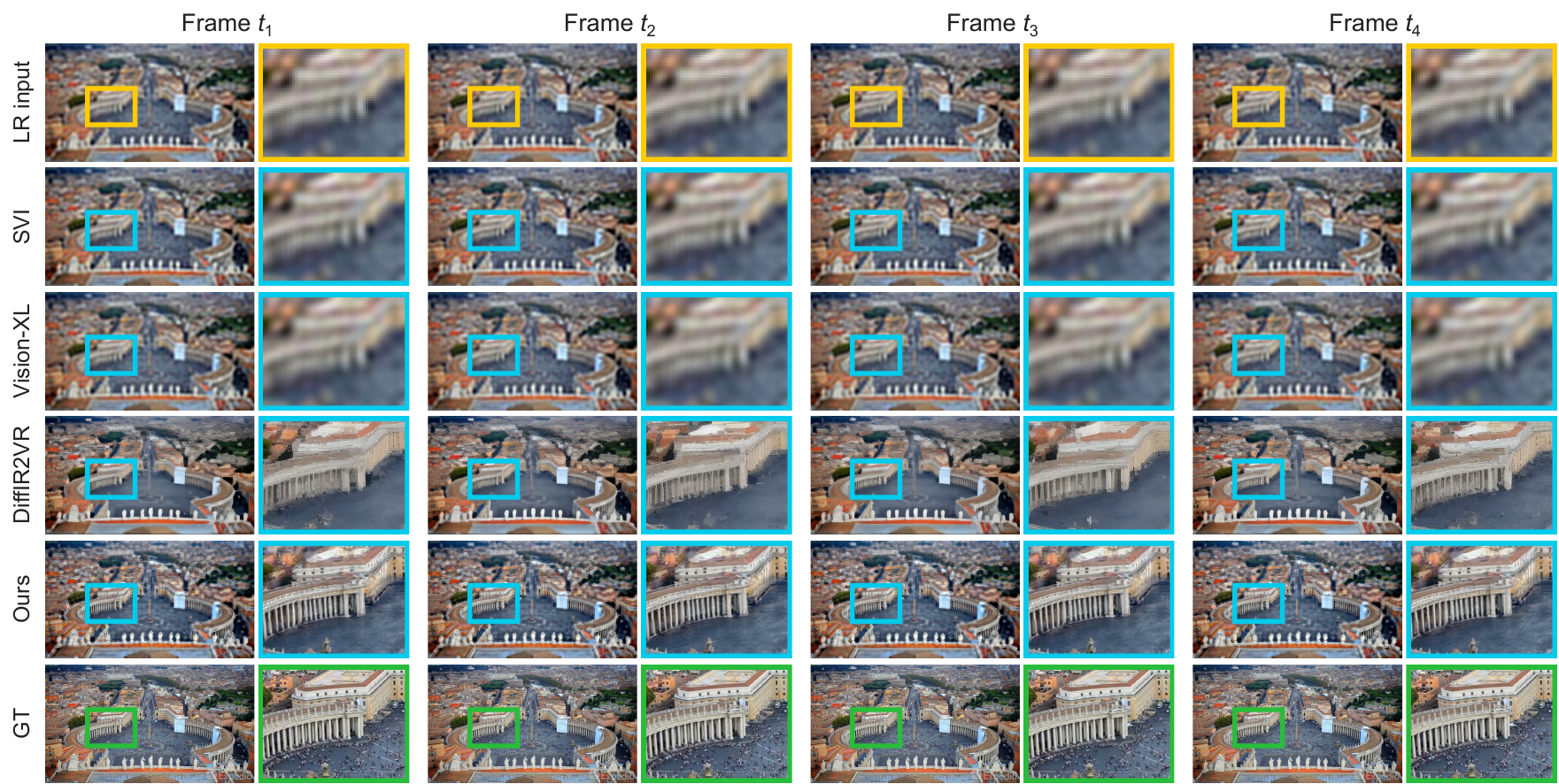}
   \caption{
    \textbf{VSR temporal comparison} on SPMCS \texttt{RMVTG\_024} at four equally spaced time steps $t_1$--$t_4$ (frames 1, 11, 21, and 31). The zoomed-in regions highlight the colonnade. SVI and Vision-XL remain blurry, while DiffIR2VR sharpens the overall outline but produces the individual pillars and upper building details as merged, noisy structures. In contrast, \methodname clearly resolves the individual pillars and restores the details on the upper part of the building while maintaining temporal consistency across all four frames.}
   \label{fig:vsr_supp4}
\end{figure*}

In this section, we present additional qualitative comparisons with all baselines for both low-light video enhancement (LLVE) and video super-resolution (VSR). Each figure shows four equally spaced frames of a sequence with a zoomed-in region next to each frame, so both per-frame quality and temporal consistency can be assessed. For LLVE, Fig.~\ref{fig:llve_supp1} extends the comparison in Fig.~\ref{fig:llve_temporal} to all supervised and zero-shot baselines, and Fig.~\ref{fig:llve_supp2} shows an additional scene from SDSD Outdoor. For VSR, Fig.~\ref{fig:vsr_supp1} extends the comparison in Fig.~\ref{fig:vsr_temporal} to all zero-shot baselines, and Figs.~\ref{fig:vsr_supp2}--\ref{fig:vsr_supp4} show additional scenes from RealVSR and SPMCS. Across these examples, the baselines either remain blurry or produce sharp details that are hallucinated and inconsistent across frames, while \methodname recovers sharp, faithful details that stay consistent over time. Detailed observations for each example are provided in the corresponding figure captions.

\end{document}